\documentclass[11pt]{article}

\usepackage[preprint]{acl}
\usepackage{times}
\usepackage{latexsym}
\usepackage[T1]{fontenc}
\usepackage[utf8]{inputenc}
\usepackage{microtype}
\usepackage{inconsolata}
\usepackage{amsmath}
\usepackage{amssymb}
\usepackage{amsthm}
\usepackage{booktabs}
\usepackage{graphicx}
\usepackage{xcolor}
\usepackage{enumitem}
\usepackage{xspace}
\usepackage{tikz}
\usetikzlibrary{arrows.meta,calc,positioning}
\usepackage{algorithm}
\usepackage{algpseudocode}

\newtheorem{proposition}{Proposition}

\newcommand{\method}{\textup{\textsc{Twin}}\xspace}
\newcommand{\E}{\mathbb{E}}
\newcommand{\Var}{\mathrm{Var}}
\newcommand{\Cov}{\mathrm{Cov}}

\title{Same Noise, Different Step: Coupled Counterfactual Probes for Choosing Where Language Models Branch}

\author{
Jingyi Li$^{*1}$,
Xinyi Chen$^{*2}$,
Siyuan Guo$^{*3}$,
Yutong Zhang$^{1}$,\\
\textbf{Wei Song}$^{1}$,
\textbf{Yiming Tang}$^{1}$,
\textbf{Haoyu Luo}$^{1}$,\\
$^{1}$School of Information Science and Engineering, Chongqing Jiaotong University\\
$^{2}$School of Computer and Communication Engineering, University of Science and Technology Beijing\\
$^{3}$College of Computer Science and Engineering, Northeastern University
}

\begin{document}
\maketitle

\begin{abstract}
Selective search branches at the few steps of a reasoning trace where a
different choice would change the outcome, found by probing: short continuations
from the original step and from alternatives, compared by a verifier.  The
comparison is noisy, because the two continuations are sampled independently,
and biased, because short continuations predict final outcomes imperfectly.  We
present \method, which generates the continuations of the original and the
alternative step with the same Gumbel noise, so each is an exact sample while the
pair differs mainly through the changed step, and estimates the effect of a step
from these paired differences.  It races checkpoints with empirical-Bernstein
bounds, so lower variance becomes fewer probes, and uses short probes only as
control variates for complete continuations, which keeps the estimate unbiased.
We prove that coupled differences are unbiased and lower in variance when paired
outcomes correlate positively, and that racing needs probes in proportion to that
variance.  With Qwen2.5-7B on MATH, GSM8K, Blocksworld, and
HumanEval, \method reaches 80.4\% macro accuracy, 1.1 points above racing with
independent probes while using 24.8\% fewer tokens, and recovers 82.1\% of the most
valuable checkpoints against 73.6\%; coupling saves tokens only with
variance-adaptive bounds.
\end{abstract}

\section{Introduction}
\label{sec:intro}

\begin{figure*}[t]
\centering
\resizebox{\textwidth}{!}{% Overview of TWIN on the toy checkpoint of Appendix B.
% Requires: tikz (arrows.meta, calc, positioning), xcolor, amsmath.
\definecolor{wInk}{HTML}{1B263B}
\definecolor{wCop}{HTML}{B5651D}
\definecolor{wSage}{HTML}{4F7942}
\definecolor{wLil}{HTML}{7E6B8F}
\def\fsm{\fontsize{7}{8.4}\selectfont}
\begin{tikzpicture}[
  >=Latex,
  head/.style={anchor=west, text=wInk, font=\small\bfseries},
  note/.style={text=wInk!80, font=\fsm, align=left, anchor=north west},
  tok/.style={draw=wInk!45, minimum width=0.5cm, minimum height=0.42cm, inner sep=0pt,
    font=\fsm, text=wInk},
  same/.style={tok, fill=wSage!22},
  diff/.style={tok, fill=wCop!22},
  noise/.style={draw=wLil!70, fill=wLil!12, minimum width=0.5cm, minimum height=0.32cm,
    inner sep=0pt, font=\fsm, text=wLil!90!black},
  cell/.style={draw=wInk!35, minimum width=0.62cm, minimum height=0.5cm, font=\fsm},
]
% ================================================ (a) shared noise
\node[head] at (-0.4,3.5) {(a) Same noise, different step};
\node[note] at (-0.35,3.15) {one Gumbel draw $g_j$ per position, shared by both};
\foreach \j in {1,...,8} \node[noise] at (0.9+\j*0.55,2.55) {$g_{\j}$};
\node[note, anchor=east] at (1.25,2.55) {noise};
\node[draw=wInk!70, fill=white, font=\fsm, minimum height=0.42cm] at (0.55,1.85) {$a_t^0$};
\node[draw=wCop!90!black, fill=wCop!12, font=\fsm, minimum height=0.42cm] at (0.55,1.2) {$a$};
\def\sD{d}
\foreach \j/\s in {1/d,2/d,3/s,4/s,5/d,6/s,7/s,8/s} {
  \ifx\s\sD
    \node[diff] at (0.9+\j*0.55,1.85) {};
    \node[diff] at (0.9+\j*0.55,1.2) {};
  \else
    \node[same] at (0.9+\j*0.55,1.85) {};
    \node[same] at (0.9+\j*0.55,1.2) {};
  \fi
}
\draw[->, wLil!60, line width=0.4pt] (0.9+3*0.55,2.38) -- (0.9+3*0.55,2.08);
\node[note] at (5.45,1.95) {$Z_0=0$};
\node[note, text=wCop!90!black] at (5.45,1.3) {$Z_a=1$};
\node[note] at (-0.35,0.85)
  {green: same token in both continuations;\\each continuation is still an exact sample};

% ================================================ (b) paired outcomes
\node[head] at (6.4,3.5) {(b) Coupling shrinks the variance};
\node[note] at (6.45,3.2) {joint law of $(Z_0,Z_a)$ with $p_0=0.5$, $p_a=0.75$};
\foreach \ox/\lab/\aa/\ab/\ba/\bb in {7.0/independent/.125/.375/.125/.375, 9.6/coupled/.25/.25/0/.5} {
  \node[font=\fsm\bfseries, text=wInk] at (\ox+0.93,2.62) {\lab};
  \node[font=\fsm, text=wInk!70] at (\ox+0.62,2.34) {0};
  \node[font=\fsm, text=wInk!70] at (\ox+1.24,2.34) {1};
  \node[font=\fsm, text=wInk!70] at (\ox+1.62,2.34) {$Z_a$};
  \node[cell] at (\ox+0.62,1.98) {\aa};
  \node[cell] at (\ox+1.24,1.98) {\ab};
  \node[cell] at (\ox+0.62,1.48) {\ba};
  \node[cell] at (\ox+1.24,1.48) {\bb};
  \node[font=\fsm, text=wInk!70] at (\ox+0.18,1.98) {0};
  \node[font=\fsm, text=wInk!70] at (\ox+0.18,1.48) {1};
  \node[font=\fsm, text=wInk!70] at (\ox+0.18,2.34) {$Z_0$};
}
\node[font=\fsm, text=wInk!80] at (7.93,1.0) {$\mathrm{Var}(Z_a{-}Z_0)=\mathbf{0.44}$};
\node[font=\fsm, text=wSage!80!black] at (10.53,1.0) {$\mathrm{Var}(Z_a{-}Z_0)=\mathbf{0.19}$};
\node[note] at (6.45,0.72) {same means and gain $0.25$; coupling needs\\$2.3\times$ fewer probes for the same interval};

% ================================================ (c) control variate
\node[head] at (12.5,3.5) {(c) Short probes as control variates};
\begin{scope}[shift={(13.2,1.15)}, x=2.0cm, y=1.85cm]
\draw[->, wInk!60, line width=0.5pt] (0,0) -- (1.08,0);
\draw[->, wInk!60, line width=0.5pt] (0,0) -- (0,1.08);
\node[font=\fsm, text=wInk!80, anchor=north] at (0.55,-0.02) {short-horizon score $X$};
\node[font=\fsm, text=wInk!80, anchor=south, rotate=90] at (-0.03,0.55) {terminal score $Y$};
\foreach \x/\y in {0.12/0.05,0.2/0.25,0.3/0.18,0.38/0.42,0.45/0.33,0.52/0.6,0.6/0.48,0.68/0.75,0.75/0.62,0.82/0.88,0.9/0.8,0.55/0.4,0.35/0.3,0.7/0.82}
  \fill[wLil] (\x,\y) circle (1.2pt);
\draw[wCop, line width=1pt] (0.08,0.04) -- (0.95,0.9);
\node[note, text=wCop!90!black] at (0.52,1.06) {$\rho=0.8$};
\end{scope}
\node[note, text width=4.6cm] at (12.5,0.78)
  {$\hat\mu=\bar Y_n+\alpha(\bar X_N-\bar X_n)$ is unbiased for the terminal value; at costs 1 and 6, the best mix is about 3 short probes per complete one, and at equal cost the variance is $0.76\times$ that of complete probes alone};
\end{tikzpicture}}
\caption{\method on the toy checkpoint of Appendix~\ref{app:example}.
\textbf{(a)}~The continuations after the original step $a_t^0$ and after an
alternative $a$ use the same Gumbel draw at each position, so they agree on many
tokens (green) while each remains an exact sample from the model; here the
original continuation fails and the alternative succeeds.  \textbf{(b)}~With
success probabilities 0.5 and 0.75, independent probes give the difference of
outcomes a variance of 0.44, and coupled probes 0.19, which needs $2.3\times$ fewer
probes for the same confidence interval on the gain of 0.25.  \textbf{(c)}~Short
probes are used as control variates for complete continuations: with
correlation 0.8 and costs 1 and 6, the best mix is about three short probes per
complete one, and the estimate stays unbiased for the terminal value.}
\label{fig:overview}
\end{figure*}
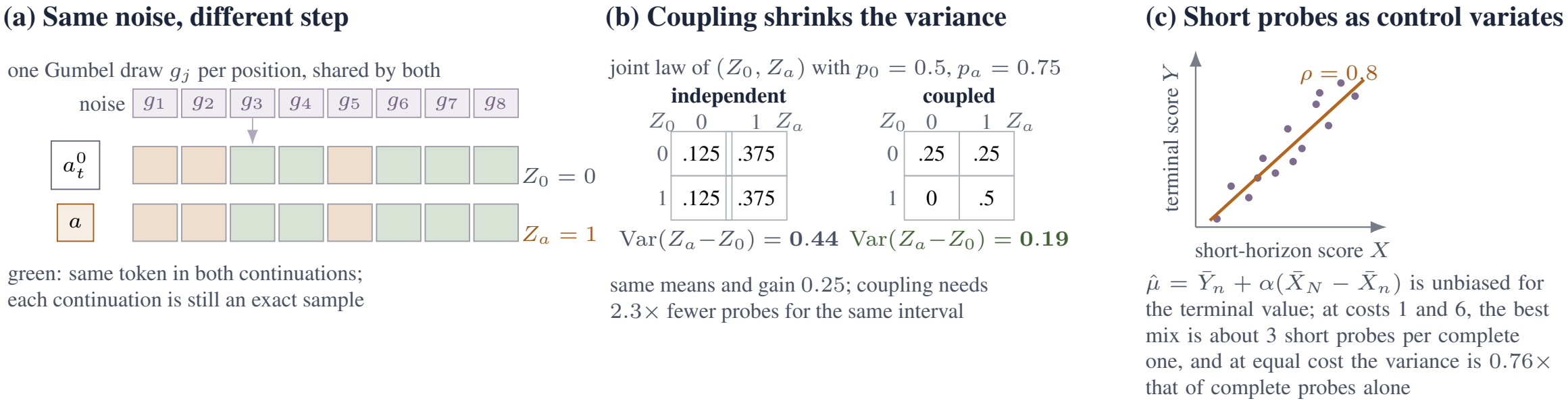

Test-time search improves language-model reasoning when it spends its budget
where it matters \citep{yao2023tot,hao2023rap,snell2024scaling}.  Selective
branching therefore asks, for each step of a draft, how much the final outcome
could improve if that step were replaced, and launches full search only at the
few steps where the answer is large.  Uncertainty is a poor guide to this
question, since a model can be uncertain about phrasing that does not matter and
confident about a choice that does \citep{kuhn2023semantic,li2025entropy}, so
the effect of a step is measured directly: continue briefly from the original
step and from a few alternatives, score the continuations with a verifier, and
compare.

The comparison is where the budget goes, and it is wasteful in two ways.  The
continuations after the original step and after an alternative are sampled
independently, so their scores differ for reasons that have nothing to do with
the step: one continuation happened to draw a lucky token and the other did not.
The variance of the difference is the sum of the two variances, and the number of
probes needed to rank checkpoints grows with it.  And short continuations are
used because complete ones are expensive, but a score after a few steps is a
biased estimate of the final outcome, and no number of short probes removes that
bias.

\method treats both as problems of estimation rather than of search.  Sampling
from a language model can be written as taking, at each position, the argmax of
the logits plus independent Gumbel noise.  \method fixes the noise and changes only
the step: the original and the alternative continuation read the same draws,
position by position, so they agree wherever the changed step does not push them
apart (Figure~\ref{fig:overview}).  Each continuation is still an exact sample, so
the difference of their scores is unbiased for the effect of the step, but much of
the luck now cancels.  This is the Gumbel-max structural causal model of
counterfactual inference \citep{oberst2019counterfactual}, applied not to explain a
past sample but to compare two futures.  The rest follows: confidence bounds that
adapt to the observed variance turn lower variance into fewer probes, and short
probes become control variates for complete ones, which removes their bias.

With Qwen2.5-7B-Instruct on MATH-500, GSM8K, Blocksworld, and HumanEval,
\method reaches 80.4\% macro accuracy under a budget of 32K tokens, 1.1 points
above racing with independent probes, with 24.8\% fewer tokens, and it recovers
82.1\% of the three most valuable checkpoints against 73.6\%.  Coupled probes save
little on their own; most of the savings appear once empirical-Bernstein bounds let
the lower variance shorten the racing.

Our contributions are:
\begin{itemize}[leftmargin=*,nosep]
  \item \textbf{Coupled counterfactual probes.}  Continuations of the original
  and alternative steps share Gumbel noise; each is an exact sample, and the
  variance of their difference falls whenever their outcomes are positively
  correlated.
  \item \textbf{Direct difference estimates with adaptive bounds.}  The value of
  a checkpoint is estimated from paired differences, which halves the error of
  estimating the two values separately, and empirical-Bernstein racing needs a
  number of probes that scales with the variance of those differences.
  \item \textbf{Unbiased multi-fidelity probes.}  Short probes serve as control
  variates for complete continuations, with a closed-form optimal ratio of the
  two, so the estimate of a step's effect targets the final outcome.
  \item \textbf{Recursive branching.}  After full search at the selected
  checkpoints, the best branch becomes the new base and its remaining steps are
  probed with the same machinery, while the best trace so far is always kept.
\end{itemize}

\section{Preliminaries}
\label{sec:prelim}

\paragraph{Checkpoints and gains.}
A base trace for problem $x$ is split into steps $a_1^0,\dots,a_T^0$, and $s_t$ is the
prefix before step $t$.  At each checkpoint, a set $\mathcal A_t$ of $M$ actions
contains the original step and $M-1$ alternatives.  A complete continuation from
$(s_t,a)$ receives a terminal score $Y\in[0,1]$ from a verifier or an exact checker,
and $Q_t(a)=\E[Y\mid s_t,a]$.  The gain of an action and the value of a checkpoint are
\begin{gather}
  \Delta_t(a)=Q_t(a)-Q_t(a_t^0),\notag\\
  G_t=\max_{a\in\mathcal A_t}\Delta_t(a)\ge0.
  \label{eq:gain}
\end{gather}
Full search is launched at the $K$ checkpoints with the largest $G_t$.

\paragraph{Probes.}
A complete probe generates a full continuation and costs $c_\ell$; a short probe
generates $H$ steps, receives a score $X\in[0,1]$ from a value estimate, and costs
$c_s<c_\ell$.  Short scores are biased: $\E[X]$ need not equal $\E[Y]$.

\paragraph{Gumbel-max sampling.}
With temperature $\beta$, sampling a token from the model's distribution over a
vocabulary $V$, possibly restricted to a nucleus $N\subseteq V$, is equivalent to
taking $\arg\max_{v\in N}\bigl(\ell(v)/\beta+g(v)\bigr)$, where $\ell$ are the logits and
$g(v)$ independent standard Gumbel variables.  A continuation is thus a deterministic
function of its context and of a sequence of noise vectors $g_1,g_2,\dots$, one per
position.

\section{\method}
\label{sec:method}

\subsection{Coupled Counterfactual Probes}
\label{sec:coupled}

For the $i$-th probe at checkpoint $t$, \method draws one noise sequence
$g^{(i)}_1,g^{(i)}_2,\dots$ from a counter-based generator keyed by the problem, the
checkpoint, the probe index, and the position, and uses it for the continuation of
every action in $\mathcal A_t$: position $j$ after the action reads $g^{(i)}_j$,
whatever the action's length.  The $M$ continuations of probe $i$ therefore share
their randomness, and the paired difference of the alternative and original scores,
\begin{equation}
  D^{(i)}_t(a)=Y^{(i)}_t(a)-Y^{(i)}_t(a_t^0),
  \label{eq:diff}
\end{equation}
cancels the part of each score that is due to the noise rather than to the action.
When the alternative changes little of what follows, the two continuations agree
on most tokens; when it changes the reasoning, they diverge, and the difference
reflects the change.

\subsection{Estimating Gains from Differences}
\label{sec:diffs}

\method estimates each gain from its paired differences,
$\widehat\Delta_t(a)=\frac1n\sum_iD^{(i)}_t(a)$, and the value of the checkpoint as
$\widehat G_t=\max\bigl(0,\max_a\widehat\Delta_t(a)\bigr)$.  Estimating the gain
directly, rather than estimating $Q_t(a)$ and $Q_t(a_t^0)$ separately and
subtracting, means that one confidence interval, on the difference, bounds the
error, instead of two (Proposition~\ref{prop:diff}).

\paragraph{Variance-adaptive racing.}
For each action, \method keeps the sample variance $\widehat V_t(a)$ of its
differences and the empirical-Bernstein radius \citep{maurer2009empirical}
\begin{equation}
  r_t(a)=\sqrt{\frac{2\widehat V_t(a)\,\lambda}{n}}+\frac{14\lambda}{3(n-1)},
  \label{eq:radius}
\end{equation}
where $\lambda=\log\bigl(2TMn(n+1)/\delta\bigr)$ makes the bounds hold uniformly over
checkpoints, actions, and sample sizes, and the constant reflects the range of
$[-1,1]$.  The checkpoint's bounds are $U_t=\max(0,\max_a\widehat\Delta_t(a)+r_t(a))$
and $L_t=\max(0,\max_a\widehat\Delta_t(a)-r_t(a))$.  Racing repeatedly probes the
unresolved checkpoint with the largest $U_t$, accepts a checkpoint when $L_t$ exceeds
the upper bounds of all but $K-1$ others, and rejects one when $K$ others have lower
bounds above its upper bound, as in fixed-confidence top-$K$ identification
\citep{gabillon2012best}.  Because the radius shrinks with the observed variance,
the coupling's reduction in variance becomes a reduction in probes.

\subsection{Short Probes as Control Variates}
\label{sec:mf}

A complete probe also yields a short score: its first $H$ steps are a short
continuation.  \method therefore draws $n$ complete coupled probes, which give both
$Y$ and $X$ differences, and $N-n$ additional short coupled probes, which give only
$X$, and estimates each gain by
\begin{equation}
  \widehat\Delta^{\mathrm{mf}}=\bar Y_n+\alpha\bigl(\bar X_N-\bar X_n\bigr),
  \label{eq:mf}
\end{equation}
where $\bar Y_n$ and $\bar X_n$ average the paired differences of the $n$ complete
probes at the two horizons and $\bar X_N$ averages the short differences of all $N$
probes.  The correction has mean zero, so the estimate is unbiased for the terminal
gain whatever the bias of short probes, and it removes the part of $\bar Y_n$'s
error that the short probes predict.  The coefficient $\alpha$ and the correlation
are estimated on development problems, so that $\alpha$ is fixed when the test
estimate is formed, and the ratio $N/n$ follows Proposition~\ref{prop:mf}.  When short
and complete scores are uncorrelated, the optimal ratio is one and the estimate
reduces to complete probes alone.

\begin{algorithm}[t]
\caption{\method}
\label{alg:twin}
\small
\begin{algorithmic}[1]
\State generate base trace; form checkpoints and actions $\mathcal A_t$
\For{each checkpoint $t$}
  \State one coupled probe of every action; update bounds
\EndFor
\While{pilot budget remains and the top-$K$ set is unresolved}
  \State $t\gets$ unresolved checkpoint with largest $U_t$
  \State draw a coupled probe at $t$: complete with prob.\ $1/r^\star$, else short
  \State update $\widehat\Delta^{\mathrm{mf}}_t(a)$, $r_t(a)$, $U_t$, $L_t$; accept or reject
\EndWhile
\State launch full search at the $K$ selected checkpoints
\State keep the best trace so far; if a branch improved it, recurse on its new steps
\end{algorithmic}
\end{algorithm}

\subsection{Recursive Branching}
\label{sec:recursive}

Full search at a checkpoint can return a trace that differs from the base after
that checkpoint, and its later steps have never been probed.  \method makes the best
complete trace found so far the new base, forms checkpoints on its steps after the
branch point, and repeats the racing with the remaining budget and the same noise
keys, so probes of shared prefixes are reused.  The returned answer is always the
best trace found, including the original base, so with an exact checker the
returned score never decreases as the recursion deepens.

\section{Analysis}
\label{sec:analysis}

\paragraph{Coupling.}
Sharing noise changes the joint distribution of paired continuations, not their
marginals.

\begin{proposition}[Coupled probes]
\label{prop:coupled}
For every action $a$, the continuation generated from $(s_t,a)$ with shared noise has
the model's distribution, so $\E[D_t(a)]=\Delta_t(a)$, and
\[
\Var\bigl(D_t(a)\bigr)=\sigma_a^2+\sigma_0^2-2\,\Cov\bigl(Y(a),Y(a_t^0)\bigr),
\]
which is smaller than under independent sampling exactly when the paired scores are
positively correlated.
\end{proposition}

\noindent\textit{Proof.}
Each continuation applies the Gumbel-max rule at every position to its own context
and to standard Gumbel noise, which yields an exact sample from the model's
next-token distribution, restricted to the nucleus if one is used; by induction over
positions, the whole continuation has the model's distribution, and so does its
score.  Linearity of expectation gives the mean of $D_t(a)$.  The variance of a
difference is the sum of the variances minus twice the covariance, and independent
sampling sets the covariance to zero.\hfill$\square$

\noindent
The proposition does not claim that the covariance is positive.  The Gumbel-max
model makes it likely when the changed step leaves the rest of the reasoning
similar, because the two continuations then compare similar logits under the same
noise and tend to choose the same tokens, a property known as counterfactual
stability \citep{oberst2019counterfactual}; when the step changes everything, the
continuations decouple and the variance returns to that of independent sampling.

\paragraph{Estimating differences directly.}
One interval per action suffices for the value of a checkpoint.

\begin{proposition}[Difference estimates]
\label{prop:diff}
If $|\widehat\Delta_t(a)-\Delta_t(a)|\le\epsilon$ for every $a\in\mathcal A_t$, then
$|\widehat G_t-G_t|\le\epsilon$.  If instead $Q_t(a)$ and $Q_t(a_t^0)$ are each estimated
within $\epsilon$ and subtracted, the error bound is $2\epsilon$.
\end{proposition}

\noindent\textit{Proof.}
The map from the vector of gains $(\Delta_t(a))_a$ to $\max(0,\max_a\Delta_t(a))$ is
1-Lipschitz in the sup norm, so an error of at most $\epsilon$ in every gain moves
$G_t$ by at most $\epsilon$.  Estimating the two values separately gives each gain an error of up to
$2\epsilon$.\hfill$\square$

\paragraph{Racing.}
Variance-adaptive bounds turn lower variance into fewer probes.

\begin{proposition}[Racing]
\label{prop:race}
With the radius of Equation~\ref{eq:radius}, racing returns the $K$ checkpoints with
the largest values with probability at least $1-\delta$, if the $K$-th and
$(K+1)$-th values differ.  Let $\Delta^\star_t$ be the distance of $G_t$ from the
midpoint between them and $\sigma^2_t$ the largest variance of the coupled
differences at $t$.  The number of probes at checkpoint $t$ is
\[
O\!\left(\Bigl(\frac{\sigma_t^2}{(\Delta^\star_t)^2}+\frac1{\Delta^\star_t}\Bigr)
\log\frac{TM}{\delta\,\Delta^\star_t}\right).
\]
\end{proposition}

\noindent\textit{Proof sketch.}
The empirical-Bernstein inequality \citep{maurer2009empirical}, with the union bound
built into $\lambda$, makes every interval valid simultaneously with probability at
least $1-\delta$; on that event, accepted checkpoints belong to the top $K$ and
rejected ones do not, by Proposition~\ref{prop:diff}.  A checkpoint stops being probed
once its radius falls below about $\Delta^\star_t/2$, and the radius is of order
$\sqrt{\sigma^2_t\lambda/n}+\lambda/n$, which gives the stated count, as in
variance-aware best-arm identification \citep{audibert2009exploration,gabillon2012best}.
Appendix~\ref{app:proofs} gives the details.\hfill$\square$

\noindent
Compared with a Hoeffding radius, which ignores variance, the count improves by the
factor $\sigma_t^2$ whenever $\sigma^2_t\gg\Delta^\star_t$, so the variance reduction of
Proposition~\ref{prop:coupled} enters the cost directly.

\paragraph{Control variates.}
The mix of short and complete probes has a closed-form optimum.

\begin{proposition}[Multi-fidelity estimate]
\label{prop:mf}
For any fixed $\alpha$, the estimate of Equation~\ref{eq:mf} is unbiased for
$\Delta_t(a)$.  With $\sigma_Y^2$, $\sigma_X^2$, and $\rho$ the variances and correlation of
complete and short differences on the same probe, its variance is minimized by
$\alpha^\star=\rho\sigma_Y/\sigma_X$, where it equals
\[
\frac{\sigma_Y^2}{n}\Bigl[1-\Bigl(1-\frac nN\Bigr)\rho^2\Bigr].
\]
Under a budget $nc_\ell+(N-n)c_s$, the variance is minimized at
$N/n=r^\star=\sqrt{(c_\ell-c_s)\rho^2/\bigl(c_s(1-\rho^2)\bigr)}$, or 1 if this is
smaller.
\end{proposition}

\noindent\textit{Proof sketch.}
$\bar X_N$ and $\bar X_n$ have the same mean, so the correction has mean zero, and
$\bar Y_n$ is unbiased by Proposition~\ref{prop:coupled}.  The variance is
$\sigma_Y^2/n+(\alpha^2\sigma_X^2-2\alpha\rho\sigma_X\sigma_Y)(1/n-1/N)$, which is quadratic in
$\alpha$ with the stated minimizer and minimum.  Writing the budget as
$n(c_\ell-c_s)+Nc_s$, a complete probe costs $c_\ell-c_s$ beyond the short probe it
contains, and minimizing the variance over $N/n$ at fixed budget gives the
two-fidelity allocation of multifidelity Monte Carlo
\citep{peherstorfer2016optimal}.\hfill$\square$

\noindent
In Figure~\ref{fig:overview}, $\rho=0.8$, $c_s=1$, and $c_\ell=6$ give $r^\star=3.0$, and at
equal cost the variance is $0.76$ times that of complete probes alone.  Short probes
used alone would carry their bias into the ranking; as control variates they only
reduce variance.

\section{Experiments}
\label{sec:experiments}

\begin{table*}[t]
\centering
\small
\setlength{\tabcolsep}{6pt}
\begin{tabular}{@{}lcccccc@{}}
\toprule
Method & MATH & GSM8K & Blocksworld & HumanEval & Macro & 7B-eq.\ tokens \\
\midrule
Direct generation & 64.8 & 86.2 & 78.0 & 61.0 & 72.5 & 4.3K \\
Self-consistency & 69.4 & 89.0 & 83.2 & 67.1 & 77.2 & 31.5K \\
Uniform tree search & 71.4 & 90.0 & 85.0 & 69.5 & 79.0 & 31.8K \\
Entropy-selected branching & 70.8 & 89.8 & 84.6 & 68.9 & 78.5 & 20.8K \\
Independent-probe racing & 71.8 & 90.4 & 85.5 & 69.5 & 79.3 & 21.0K \\
Coupled probes only & 72.2 & 90.7 & 85.8 & 70.1 & 79.7 & 20.7K \\
\method & \textbf{73.2} & \textbf{91.2} & \textbf{86.6} & \textbf{70.7} & \textbf{80.4} & \textbf{15.8K} \\
\bottomrule
\end{tabular}
\caption{Accuracy (\%; pass@1 on HumanEval) with Qwen2.5-7B-Instruct as
generator and Qwen2.5-14B-Instruct as verifier under a budget of 32K
7B-equivalent tokens per problem, averaged over three seeds, and the tokens used
per problem.  Bold marks the best value among search methods.}
\label{tab:main}
\end{table*}

\subsection{Setup}
\label{sec:setup}

Qwen2.5-7B-Instruct \citep{yang2024qwen25} generates base traces, alternatives,
and probes at temperature 0.7 and top-$p$ 0.95, and Qwen2.5-14B-Instruct scores
them.  We evaluate on MATH-500 \citep{hendrycks2021math}, 500 GSM8K problems
\citep{cobbe2021verifiers}, 500 PlanBench Blocksworld instances
\citep{valmeekam2023planbench}, and the 164 HumanEval problems
\citep{chen2021codex}, with three seeds.  Every problem has a budget of 32K
7B-equivalent tokens, in which each token of the 14B verifier counts twice.  A
base trace has at most 24 checkpoints, each with $M=4$ actions, full search is
launched at $K=3$ checkpoints, and $\delta=0.05$.  \emph{Entropy-selected branching}
picks the three checkpoints with the highest semantic entropy over actions.
\emph{Independent-probe racing} estimates the value of each checkpoint from
independent probes of the original and alternative steps, with Hoeffding bounds.
\emph{Coupled probes only} replaces its independent noise by shared Gumbel noise
and changes nothing else: it keeps Hoeffding bounds, uses short probes directly,
and does not recurse.
\method adds coupled Gumbel probes with paired-difference
estimates, empirical-Bernstein racing, control-variate multi-fidelity estimates,
and recursive branching with reuse of shared-prefix probes; Section~\ref{sec:components}
adds them one at a time.  For diagnostics, all
methods also select checkpoints on a shared frozen lattice of probes and
continuations, on which \emph{top-3 recall} is the overlap of the three selected
checkpoints with the three of largest value computed from complete continuations,
and \emph{post-selection reachability} is the share of problems with a correct
answer reachable within the budget from the selected checkpoints.

\subsection{Main Results}
\label{sec:main}

\method is the most accurate search method on every task and the cheapest
(Table~\ref{tab:main}).  Its macro accuracy is 80.4\%, 1.1 points above
independent-probe racing with 24.8\% fewer tokens, 15.8K against 21.0K, and 1.4
points above uniform tree search, which uses twice the tokens.
Selecting checkpoints by entropy is 0.8 points below independent-probe racing at a
similar cost, consistent with uncertainty being a weaker guide than a step's
effect on the outcome, and self-consistency, which spends the full budget on
independent samples, is 3.2 points below \method.

\subsection{Checkpoint Selection}
\label{sec:selection}

\begin{table}[t]
\centering
\small
\setlength{\tabcolsep}{4pt}
\begin{tabular}{@{}lccc@{}}
\toprule
Selection & Recall & Reach & Acc. \\
\midrule
Entropy & 61.9 & 79.7 & 78.5 \\
Independent, Hoeffding & 73.6 & 81.0 & 79.3 \\
Coupled, Hoeffding & 77.8 & 81.3 & 79.7 \\
Coupled, empirical Bernstein & 80.2 & 81.6 & 79.9 \\
\method & \textbf{82.1} & \textbf{82.0} & \textbf{80.4} \\
\bottomrule
\end{tabular}
\caption{Checkpoint selection on the frozen lattice (\%): recall of the three most
valuable checkpoints, post-selection reachability within the budget, and accuracy.
Rows add components cumulatively.
The lattice's oracle reachability is 85.1\% and its budget-constrained
reachability 83.0\%.}
\label{tab:selection}
\end{table}

\method selects better checkpoints (Table~\ref{tab:selection}).  Independent
probes recover 73.6\% of the three most valuable checkpoints, against 61.9\% for
entropy.  Coupling raises recall to 77.8\% even with Hoeffding bounds, since paired
differences rank checkpoints more reliably for the same probes, empirical-Bernstein
racing to 80.2\%, and the full method to 82.1\%.  Better selection leaves more correct
answers within reach: post-selection reachability rises from 81.0\% with independent
probes to 82.0\% with \method, 1.0 point below the 83.0\% that any selection could reach
within the budget.  The remaining search gap between reachability and accuracy is
1.6 points for \method, so most of its remaining error lies in the search launched
from the selected checkpoints rather than in their selection.

\subsection{Adding the Components}
\label{sec:components}

\begin{table}[t]
\centering
\small
\begin{tabular}{@{}lcc@{}}
\toprule
Configuration & Accuracy & Tokens \\
\midrule
Independent probes, Hoeffding & 79.3 & 21.0K \\
$+$ coupled probes & 79.7 & 20.7K \\
$+$ empirical-Bernstein racing & 79.9 & 17.2K \\
$+$ control variates & 80.1 & \textbf{15.1K} \\
$+$ recursive branching (\method) & \textbf{80.4} & 15.8K \\
\bottomrule
\end{tabular}
\caption{Adding \method's components one at a time: macro accuracy (\%) and
7B-equivalent tokens per problem.}
\label{tab:components}
\end{table}

Table~\ref{tab:components} adds the components in order.  Coupling the probes alone
raises accuracy by 0.4 points but saves only 0.3K tokens, because a Hoeffding radius
does not depend on the observed variance, so the lower variance of coupled
differences cannot shorten the racing.  Empirical-Bernstein racing turns that
variance into savings: it cuts the cost from 20.7K to 17.2K tokens and adds 0.2
points, which is the interaction that Proposition~\ref{prop:race} predicts.
Replacing biased short probes by control variates adds 0.2 points and saves another
2.1K tokens.  Recursive branching adds 0.3 points for 0.7K more tokens, the only
component that raises the cost.

\section{Related Work}
\label{sec:related}

\paragraph{Search and selective branching.}
Chain-of-thought and self-consistency establish single-path and sampling baselines
\citep{wei2022cot,wang2023selfconsistency}, Tree of Thoughts and RAP search over
partial traces \citep{yao2023tot,hao2023rap}, and test-time compute can substitute
for model scale when it is allocated well \citep{snell2024scaling,muennighoff2025s1}.
Entropy-gated branching expands uncertain steps \citep{li2025entropy}, and
Chain-in-Tree asks the model whether to branch \citep{li2025chainintree}.  SWAP plans
over an entailment graph of reasoning steps \citep{xiong2025deliberate}, MLR separates
plan descriptors from step execution \citep{xiong2026enhancing}, and DeepControl
regulates how much retrieved evidence a search-augmented agent acquires
\citep{xiong2026adaptive}.  Verifiers and process supervision score traces and steps
\citep{cobbe2021verifiers,lightman2023verify}, and semantic uncertainty measures
dispersion by meaning \citep{kuhn2023semantic}.  \method takes the value of changing a
step as its target and is concerned with estimating it efficiently.

\paragraph{Counterfactual generation.}
The Gumbel-max structural causal model supports counterfactual inference for
discrete choices \citep{oberst2019counterfactual}, and it has been used to generate
counterfactual tokens and strings from language models, to ask how an observed text
would have changed under an intervention \citep{chatzi2024counterfactual,ravfogel2024gumbel}.
\method uses the same construction forward, to couple fresh continuations of two
choices so that their comparison is less noisy.

\paragraph{Variance reduction and adaptive sampling.}
Common random numbers reduce the variance of simulated comparisons by sharing
randomness between the systems being compared \citep{glasserman1992crn}, and
multifidelity Monte Carlo combines cheap and expensive models through control
variates \citep{peherstorfer2016optimal}.  Empirical-Bernstein bounds adapt
confidence intervals to the observed variance \citep{maurer2009empirical}, and
variance-aware bandits and best-arm identification exploit them
\citep{audibert2009exploration,gabillon2012best}.  \method brings these tools to the
probes that decide where a language model should branch.

\section{Conclusion}
\label{sec:conclusion}

Deciding where a reasoning trace should branch is an estimation problem, and its
two sources of error, the luck of independent continuations and the bias of short
ones, can both be addressed without more search.  \method couples the continuations
of the original and alternative steps through shared Gumbel noise, estimates gains
from paired differences with variance-adaptive bounds, and uses short probes only as
control variates for complete ones.  Its guarantees are stated for the model's own
sampling distribution, and the variance it saves is whatever the coupling makes the
paired outcomes share.  On four tasks, \method improves accuracy over independent
probes by 1.1 points with a quarter fewer tokens and selects the most valuable
checkpoints more often.

\section*{Limitations}

Coupling reduces variance only when paired outcomes are positively correlated,
which is likely when an alternative step leaves the rest of the reasoning similar and
unlikely when it changes everything; in the second case \method falls back to the
variance of independent probes.  Shared noise requires control over the sampler,
which hosted models may not offer, and it interacts with batched decoding as
described in Appendix~\ref{app:impl}.  The control-variate coefficient and the
fidelity ratio are estimated on development problems and may transfer imperfectly.
The gains are measured by a verifier, whose errors \method inherits, and on our
lattices 1.6 points of accuracy are lost in the search after the checkpoints are
selected.

\bibliography{references}

\newpage
\appendix

\section{Worked Example}
\label{app:example}

This appendix recomputes Figure~\ref{fig:overview}.

\paragraph{Shared noise.}
At a checkpoint, the original step $a_t^0$ and an alternative $a$ are each continued
for eight positions with the same Gumbel draws $g_1,\dots,g_8$.  The two continuations
choose the same token at positions 3, 4, 6, 7, and 8 and different tokens at
positions 1, 2, and 5.  The original continuation fails the check, $Z_0=0$, and the
alternative passes, $Z_a=1$.

\paragraph{Variance.}
Let the success probabilities be $p_0=0.5$ and $p_a=0.75$, so the gain is 0.25.
Independent probes give the joint probabilities $0.125$, $0.375$, $0.125$, and $0.375$
for the outcomes $(Z_0,Z_a)=(0,0)$, $(0,1)$, $(1,0)$, and $(1,1)$.  The difference
$Z_a-Z_0$ is $1$ with probability $0.375$, $-1$ with probability $0.125$, and 0 otherwise,
so its second moment is $0.5$ and its variance $0.5-0.25^2=0.4375$.  The coupled joint
law in the figure, $0.25$, $0.25$, $0$, and $0.5$, has the same marginals, since
$\Pr[Z_0=1]=0+0.5$ and $\Pr[Z_a=1]=0.25+0.5$, but the difference is 1 with probability
$0.25$ and 0 otherwise, with variance $0.25-0.25^2=0.1875$.  The ratio
$0.4375/0.1875=2.33$ is the factor by which the number of probes for an interval of a
given width falls, and the covariance $0.5-0.5\cdot0.75=0.125$ corresponds to a
correlation of $0.125/\sqrt{0.25\cdot0.1875}=0.58$.

\paragraph{Control variates.}
With correlation $\rho=0.8$ between short and complete differences, a short probe of
cost $c_s=1$ and a complete probe of cost $c_\ell=6$, Proposition~\ref{prop:mf} gives
$r^\star=\sqrt{5\cdot0.64/0.36}=2.98$ short probes per complete probe.  For a fixed
number $n$ of complete probes, the variance is
$1-(1-1/2.98)\cdot0.64=0.575$ times that of complete probes alone.  At equal cost, the
mix buys complete probes at $6+1.98=7.98$ units each instead of 6, so its variance is
$0.575\cdot7.98/6=0.76$ times that of spending the whole budget on complete probes.

\section{Proofs}
\label{app:proofs}

\paragraph{Proposition~\ref{prop:race}.}
For a difference $D\in[-1,1]$, the variable $(D+1)/2$ lies in $[0,1]$, and the
empirical-Bernstein inequality of \citet{maurer2009empirical} bounds its mean within
$\sqrt{2\widehat V'\log(2/\delta')/n}+7\log(2/\delta')/(3(n-1))$ of the sample mean with
probability at least $1-\delta'$, where $\widehat V'=\widehat V/4$.  Scaling back gives
the radius of Equation~\ref{eq:radius} with $\lambda=\log(2/\delta')$.  Choosing
$\delta'=\delta/\bigl(TMn(n+1)\bigr)$ and summing over checkpoints, actions, and
$n\ge1$ bounds the probability that any interval fails by $\delta$.  On the event that
all intervals hold, Proposition~\ref{prop:diff} gives $L_t\le G_t\le U_t$ for every
checkpoint, so a checkpoint accepted because its lower bound exceeds the upper bounds
of all but $K-1$ others is among the top $K$, and symmetrically for rejection.  The
radius at checkpoint $t$ is at most $c(\sqrt{\sigma^2_t\lambda/n}+\lambda/n)$ for a
constant $c$ once the sample variance concentrates, and checkpoint $t$ is resolved when
the radius falls below $\Delta^\star_t/2$; solving for $n$ gives
$n=O\bigl((\sigma_t^2/(\Delta^\star_t)^2+1/\Delta^\star_t)\lambda\bigr)$, and $\lambda$ at
this $n$ is $O(\log(TM/(\delta\Delta^\star_t)))$.

\paragraph{Proposition~\ref{prop:mf}.}
Write $\bar X_N=\frac nN\bar X_n+\bigl(1-\frac nN\bigr)\bar X'$, where $\bar X'$ averages
the $N-n$ short-only probes, which are independent of the complete probes.  Then
$\bar X_N-\bar X_n=\bigl(1-\frac nN\bigr)(\bar X'-\bar X_n)$, whose mean is zero, and
\begin{align*}
\Var(\widehat\Delta^{\mathrm{mf}})&=\frac{\sigma_Y^2}n+\Bigl(\frac1n-\frac1N\Bigr)\\
&\quad\times\bigl(\alpha^2\sigma_X^2-2\alpha\rho\sigma_X\sigma_Y\bigr).
\end{align*}
Minimizing over $\alpha$ gives $\alpha^\star=\rho\sigma_Y/\sigma_X$ and the stated minimum.
For the allocation, set $N=rn$ with $r\ge1$; the budget is $n\bigl(c_\ell+(r-1)c_s\bigr)$,
so at a fixed budget the variance is proportional to
$\bigl(c_\ell+(r-1)c_s\bigr)\bigl(1-(1-1/r)\rho^2\bigr)$.  Its derivative in $r$ vanishes at
$r^2c_s(1-\rho^2)=(c_\ell-c_s)\rho^2$, which gives $r^\star$; if $r^\star<1$, the
constraint $r\ge1$ binds.

\section{Coupled Decoding}
\label{app:impl}

\paragraph{Noise.}
Noise is generated on demand by a counter-based generator keyed by the problem, the
checkpoint, the probe index, the position, and the token identifier, so that no noise
array over the vocabulary is stored and every action at a checkpoint reads the same
value for the same position and token.  The Gumbel transform of a uniform draw $u$ is
$-\log(-\log u)$.

\paragraph{Truncation and temperature.}
Temperature divides the logits before the noise is added, and nucleus truncation
restricts the argmax to the nucleus of each context.  Because the nucleus depends on
the context, two coupled continuations may choose from different sets at the same
position; each still samples exactly from its own truncated distribution, and the
coupling is preserved for tokens in both nuclei.

\paragraph{Batching.}
The continuations of the $M$ actions of a probe are decoded in one batch, each row
reading the noise of its own position.  Rows of different lengths are padded, and the
noise is indexed by the position after the action rather than by the absolute
position in the batch, so padding does not shift the coupling.

\end{document}